\pdfoutput=1
\documentclass[5p,times]{elsarticle}
\usepackage[T1]{fontenc}
\usepackage{amsmath,amssymb,mathtools,booktabs,tabularx,graphicx}
\usepackage{microtype}
\usepackage{xcolor}
\usepackage{pifont}
\usepackage{capt-of}
\usepackage{float,xurl}
\usepackage{algorithm}
\usepackage[noend]{algpseudocode}
\usepackage[hidelinks]{hyperref}
\hypersetup{pdftitle={Small Generative Models Learn Better in Latent Coordinates Shaped by Large Ones}}
\biboptions{sort&compress}
\journal{Neurocomputing}
\DeclareMathOperator{\tr}{tr}
\DeclareMathOperator{\sg}{sg}
\DeclareMathOperator{\col}{col}
\newcommand{\FM}{\mathcal L_{\mathrm{FM}}}
\newcommand{\Lref}{\mathcal L_{\mathrm{ref}}}
\newcommand{\SB}{S_{\mathrm B}}
\newcommand{\Ss}{S_{\mathrm S}}
\newcommand{\SBx}{S_{\mathrm{Bx}}}
\newcommand{\Ssx}{S_{\mathrm{Sx}}}
\newcommand{\SL}{S_{\mathrm L}}
\newcommand{\Pp}{P_{\!\perp}}

\begin{document}
\begin{frontmatter}
\title{Small Generative Models Learn Better in Latent Coordinates Shaped by Large Ones}
\author[aff1]{Shiyu Chen}
\ead{cyrilcsy@gmail.com}
\author[aff1]{Jinjia Zhou\corref{cor1}}
\ead{zhou@hosei.ac.jp}
\cortext[cor1]{Corresponding author.}
\affiliation[aff1]{organization={Hosei University},
            addressline={3-7-2 Kajino-cho},
            city={Koganei},
            state={Tokyo},
            statesep={},
            postcode={184-8584},
            country={Japan}}

\begin{abstract}
A frozen visual tokenizer often serves generative models of different sizes. We adapt its latent coordinates without changing reconstruction. During joint training, a model's prediction errors shape an invertible linear interface with 295K degrees of freedom. On class-conditional ImageNet $256\times256$ with RAE-DINOv2 latents, DiT-B spends one eighth of its budget shaping the interface and continues training on the frozen coordinates. Under velocity prediction, its FID-50K falls from 22.94 to 20.81 at equal total training compute. Should each model then shape its own coordinates? For DiT-S, whose width is half the token dimension, self-shaping gives an FID-50K of 55.65, compared with 56.84 without an interface. With the same training budget, DiT-S reaches 43.34 in coordinates shaped by DiT-B. We therefore propose CALI (Capacity-Aware Latent Interface), which transfers a frozen interface from a wide model to a narrow one. With clean-latent prediction, DiT-S scores 27.32 without an interface, 25.36 with self-shaping and 22.82 with CALI. Under velocity prediction, errors in the directions DiT-S cannot output account for about two thirds of its loss but matter little for its samples. Yet its own interface stretches low-variance directions where these errors are large. Among the remaining directions, DiT-S errs most along high-variance ones, as does DiT-B. The interface shaped by DiT-B stretches these directions, helping DiT-S capture more of their variation and reduce its average prediction error there. A narrow model's own errors can thus mislead the adaptation of its coordinates, while a wider model's errors reveal which directions it benefits from stretching. %
\end{abstract}

\end{frontmatter}

\section{Introduction}
\label{sec:intro}
In two-stage image generation, a visual tokenizer encodes images into latents and decodes them back into images. A generative model learns the distribution of these latents~\citep{rombach2022ldm,peebles2023dit,zheng2026rae}. Models of different sizes often share a frozen tokenizer. Each receives the same coordinates, normalized using the same latent statistics. Yet the models can differ sharply in how well they learn in these coordinates. For high-dimensional representation latents, RAE reports that a standard DiT trains well only when its width is at least the token dimension~\citep{zheng2026rae}. Throughout the paper, we call a model narrow when its width is below the token dimension and wide otherwise. The RAE-DINOv2 latents used here have 768 channels per token, so a DiT-S of width 384 is narrow and a DiT-B of width 768 is wide.

\begin{figure*}[tp]
\centering
\includegraphics[width=\linewidth]{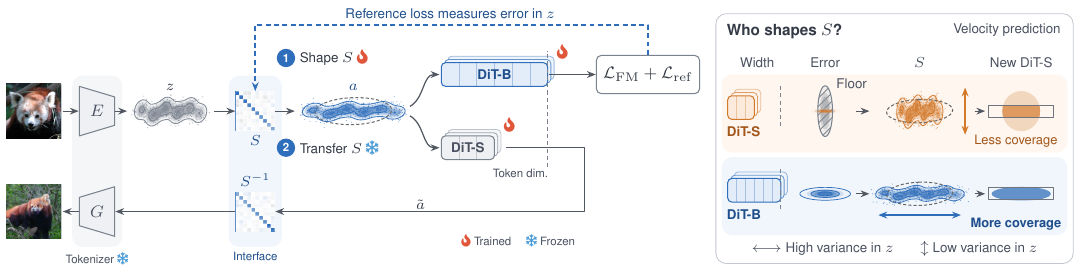}
\caption{CALI separates the model that shapes the coordinates from the one that uses them. Each cell represents 128 channels. The dashed vertical line marks the token dimension. \textbf{Left.} DiT-B and $S$ train jointly for $1/8$ of the DiT-B budget. The reference term measures errors in tokenizer coordinates $z$. Once $S$ is frozen, DiT-B can continue and a new DiT-S can train independently. Both use $S^{-1}$ before decoding. \textbf{Right.} Under velocity prediction, the interface shaped by DiT-S stretches low-variance directions where the error of DiT-S outside its output subspace is large (hatching). The interface shaped by DiT-B stretches high-variance directions, so the output subspace of a new DiT-S (box) captures more of their variation. Dashed ellipses show the original spread of $z$.}
\label{fig:overview}
\end{figure*}

One way to improve generation is to adapt the tokenizer, which can also change reconstruction~\citep{yao2025vavae,leng2025repae}. Another is to change the generative model's architecture, probability path or output parameterization~\citep{zheng2026rae,rjf,rit,diffusibility}. We ask how much can be gained by changing only the coordinates. An invertible interface transforms the latents before the generative model sees them, and its inverse restores the original coordinates before decoding (Fig.~\ref{fig:overview}). This preserves reconstruction while changing the distribution the model learns. Can we learn coordinates that serve the model better than the usual normalized coordinates?

We learn the coordinates jointly with the generative model and then freeze them (\S\ref{sec:method}). The main difficulty is that the interface itself sets the coordinates in which the model incurs its loss. A nonlinear interface trained on this loss alone improves a validation likelihood bound even as the quality of decoded samples deteriorates. We therefore give the interface a second objective that measures the model's prediction error in the fixed tokenizer coordinates. With this objective, the nonlinear interface learns mainly a per-token linear stretch, so we learn such a stretch directly (\S\ref{sec:probe}). %

This procedure works for DiT-B. At equal total training compute, including the cost of shaping the interface, DiT-B learns faster and generates better images in its own adapted coordinates (\S\ref{sec:learn}). The speedup also appears on a second tokenizer. Even a new DiT-B can use the frozen coordinates, so their benefit survives a change of model weights. %

Since the model's own errors guide adaptation, it seems natural to let each model shape its own coordinates. This would tailor the interface to the difficulties that particular model encounters. Could a different model provide a better signal?

For DiT-S, a wider model does. We train two new DiT-S models on frozen interfaces, one shaped by DiT-S and one by DiT-B. Under velocity prediction, the second model needs only half its budget to surpass the first model at full budget (\S\ref{sec:transfer}). We call the method \emph{Capacity-Aware Latent Interface} (CALI). A wide model shapes an interface during the first eighth of its budget and can continue training on it while other models reuse it (Fig.~\ref{fig:overview}). CALI also improves DiT-S when it predicts clean latents directly ($x$-prediction), a recent state-of-the-art parameterization for high-dimensional representation latents~\citep{rit,diffusibility}. %

Why should DiT-B's errors tell us which coordinates suit DiT-S? In the 768-dimensional token space, DiT-S can vary its predictions along at most 384 independent directions. Its output layer learns which directions these are. Under velocity prediction, most of its loss comes from errors outside this output subspace, where the network must predict a constant even though the target contains random noise. Its own interface stretches the low-variance directions where these errors are large (\S\ref{sec:misalign}). Yet these errors matter little for the images DiT-S generates (\S\ref{sec:oracle}). %

Within its output subspace, DiT-S has the most difficulty predicting the dominant high-variance directions, which we call \emph{content directions}. DiT-B also makes its largest errors along these directions. Its interface stretches them, and a new DiT-S captures more of their variation and predicts them more accurately on average. As this account predicts, a wider shaper helps less under $x$-prediction, whose target contains no noise, and makes little difference for a target as wide as DiT-B (\S\ref{sec:gap}). %

The paper makes three contributions.
\begin{itemize}
  \item \textbf{Learned latent coordinate adaptation.} We learn a volume-preserving linear stretch from prediction errors. It speeds up learning and improves sample quality at fixed reconstruction (\S\ref{sec:method}, \S\ref{sec:learn}).
  \item \textbf{Cross-capacity coordinate transfer.} A narrow model learns better on a frozen interface shaped by a wide model than on one shaped by a model of its own size. This advantage persists under $x$-prediction (\S\ref{sec:transfer}).
  \item \textbf{Capacity-induced misalignment of adaptation signals.} The errors that dominate a narrow model's loss need not be the main obstacle to better samples. We show how the model's width and prediction target affect which directions it stretches (\S\ref{sec:mechanism}). %
\end{itemize}

\section{Related work}
\paragraph{Changing the tokenizer} VA-VAE aligns the VAE latent space with features of a vision foundation model to address the trade-off between reconstruction and generation~\citep{yao2025vavae}. REPA-E tunes the VAE end to end together with the generative model. With the diffusion loss alone, this degrades generation; it works once the VAE is trained through a representation-alignment loss, and the tuned VAE can then serve as the tokenizer of new generative models~\citep{leng2025repae}. An interface trained on the generative loss alone fails in a similar way, although it is invertible and leaves reconstruction unchanged (\S\ref{sec:objective}). In both cases, the loss is measured in coordinates that the trained map itself sets. CALI avoids this without an external target, by measuring the error in the fixed tokenizer coordinates.

\paragraph{Changing the generative model} RAE meets the width requirement with a shallow but wide DDT head~\citep{zheng2026rae}. RJF replaces Euclidean flow matching with Riemannian flow matching on the sphere. In a setting almost identical to ours, this lowers the FID of DiT-B from 24.32 to 6.77~\citep{rjf}. RiT and Diffusibility change the output parameterization to $x$-prediction~\citep{rit,diffusibility}. RiT trains a vanilla DiT-XL with $x$-prediction on DINOv2-S features and reaches an FID of 1.45 on ImageNet $256\times256$ without guidance. Section~\ref{sec:discussion} relates RJF and $x$-prediction to the width floor.

\paragraph{Changing the coordinates} The normalization mentioned in \S\ref{sec:intro} is a scaling or a per-channel standardization~\citep{rombach2022ldm,zheng2026rae}. Nützel et al.\ place an invertible bi-Lipschitz adapter between a frozen autoencoder and a flow model on medical images~\citep{nutzel2026semantic}. They train it once, before any flow model, to align the adapted latents with a frozen semantic teacher, and undo it before decoding. This adapter is the object closest to our interface. Existing coordinates are thus either fixed statistics or shaped by an external teacher. A teacher gives the same coordinates to every generative model, so it does not raise the question that \S\ref{sec:transfer} and \S\ref{sec:mechanism} answer: which model should shape them.

\paragraph{Transfer across models} Distillation transfers the function of a large model to a small one~\citep{hinton2015distilling}. Cross-space distillation trains a lightweight bridge that maps the latents of a one-step student into the latent space of a larger teacher, across VAEs and resolutions; the bridge is then frozen, and the teacher supervises the student through it~\citep{nguyen2026cross}. $\mu$Transfer and DoReMi go in the other direction: small models set the hyperparameters or the data mixture of large ones~\citep{yang2021tensor,xie2023doremi}. In CALI, the wide model passes on only the coordinates. The narrow model learns from real latents with its own flow-matching loss and never uses the outputs of the wide model.

\section{Preliminaries}
\label{sec:prelim}
\subsection{Flow matching on a frozen tokenizer}
Let a frozen visual tokenizer consist of an encoder $E$ and a decoder $G$. Let $z\in\mathbb R^{N\times D}$ be the latent after the tokenizer's own normalization, with $N$ tokens and $D$ channels; the inverse normalization is absorbed into $G$. The generative model performs flow matching along straight paths~\citep{lipman2023fm} in coordinates $a$ (\S\ref{sec:interface}). Time $t=1$ corresponds to pure noise. With $\epsilon\sim\mathcal N(0,I)$, the class label $y$ and the predicted velocity $v_\theta$, the error $e$ and the loss are
\begin{equation}
 \begin{gathered}
 a_t=(1-t)a+t\epsilon,\qquad
 e=v_\theta(a_t,t,y)-(\epsilon-a),\\
 \FM=\frac{1}{ND}\,\mathbb E\|e\|_F^2 .
 \end{gathered}
 \label{eq:fm}
\end{equation}
The velocity gives a one-step clean estimate $a_t-t v_\theta=a-te$. Under $x$-prediction~\citep{rit,diffusibility}, the network outputs a clean latent $\hat a$ directly. We use $v_\theta=(a_t-\hat a)/\max(t,0.05)$ in Eq.~\eqref{eq:fm}. The two clean estimates coincide for $t\geq 0.05$.

\subsection{Invertible interface}
\label{sec:interface}
The interface $A$ maps $z$ to the coordinates seen by the generative model, $a=A(z)$; the generative model learns and samples in $a$, and a sample $\tilde a$ yields the image $G(A^{-1}(\tilde a))$. For real latents, $G(A^{-1}(A(z)))=G(z)$, so reconstruction is unchanged; the identity $A$ is the baseline without an interface. Changing $A$ changes only the data endpoint of the path; the noise endpoint stays isotropic in $a$. For our symmetric linear interface $a=\mu+(z-\mu)S$, an error $e_z$ in tokenizer coordinates appears as $e_a=e_zS$ in $a$, and the loss measures $\|e_a\|^2=e_zS^2e_z^\top$. We call $q^\top Sq$ the gain of the interface along a unit direction $q$. An error along $q$ is weighted by $q^\top S^2q=\|Sq\|^2$, which by the Cauchy--Schwarz inequality is at least the squared gain, with equality when $q$ is an eigendirection of $S$. Regression quality in $a$ and decoding quality in $z$ can thus come apart.

\section{Method: Capacity-Aware Latent Interface}
\label{sec:method}
CALI separates two roles. The \emph{shaper} trains jointly with the interface. The \emph{target} learns in the resulting frozen coordinates. The shaper can continue as the target, or a new model can start from scratch (Fig.~\ref{fig:overview}, Algorithm~\ref{alg:cali}).

\subsection{Objective: error in tokenizer coordinates}
\label{sec:signal}
Let $\sg$ be the stop-gradient operator. The reference term maps the one-step estimate back to tokenizer coordinates and compares it with $z$:
\begin{equation}
 \Lref=\frac{1}{ND}\,\mathbb E\!
 \left[\frac{\|A^{-1}(A(z)-t\,\sg(e))-z\|_F^2}{t^2}\right].
 \label{eq:reference}
\end{equation}
The factor $1/t^2$ brings the deviation of the clean endpoint back to the scale of the velocity error. During shaping, the generative model receives gradients from $\FM$ only, while the interface receives gradients from $\FM+\lambda\Lref$, with $\lambda=1$. The generative loss alone can decrease because the coordinates change, even while decoded quality deteriorates (\S\ref{sec:objective}). The reference term fixes the units of the error even as the interface changes. We stop gradients through the entire error $e$, including its target, so this term updates the interface through the coordinate maps alone.

\subsection{Linear interface and adaptation signal}
\label{sec:linear}
Our nonlinear interface experiments motivate a simple per-token linear stretch (\S\ref{sec:probe}). We write tokens as row vectors, let $\mu$ be the fixed token mean of the training latents, and define
\begin{equation}
 \begin{gathered}
 H_0=H-\frac{\tr H}{D}I,\qquad
 S=\exp(H_0),\\
 A(z)=\mu+(z-\mu)S,\qquad
 A^{-1}(a)=\mu+(a-\mu)S^{-1},
 \end{gathered}
 \label{eq:linear}
\end{equation}
where $H$ is symmetric, the mean is broadcast over tokens, and $H=0$ at initialization. $S$ is symmetric positive-definite (SPD) with $\det S=1$, so the interface is invertible and volume-preserving and fixes $\mu$. By the polar decomposition, $S$ is the stretch part of an invertible linear map, with no free rotation or translation. For $D=768$, $S$ has $D(D+1)/2-1=295{,}295$ degrees of freedom. %

Substituting Eq.~\eqref{eq:linear} into Eq.~\eqref{eq:reference} gives the mapped-back difference $-t\,\sg(e)S^{-1}$. With the uncentered second moment of the error
\begin{equation}
 \Sigma_e=\frac1N\,\mathbb E\big[\sg(e)^\top\sg(e)\big],
 \qquad
 \Lref=\frac1D\tr\big(S^{-1}\Sigma_e S^{-1}\big).
 \label{eq:trace}
\end{equation}
The shaper enters the reference term only through $\Sigma_e$, the second moment of its errors in $a$. We call this matrix the \emph{adaptation signal}. The inverse stretch maps the errors back to $z$ for scoring. For a fixed $\Sigma_e\succ0$, the reference term is minimized by $S^\star=\big(\Sigma_e/(\det\Sigma_e)^{1/D}\big)^{1/2}$, which amplifies the directions in which the errors of the shaper are large (\ref{app:optimum}). Because the interface is also trained on $\FM$, $S^\star$ describes where the reference term pulls the interface; \S\ref{sec:misalign} and \S\ref{sec:wide} measure how closely shaped interfaces follow it.

\subsection{Shaping, freezing, and transfer}
\label{sec:schedule}
We initialize the interface as the identity and train it jointly with the shaper (\S\ref{sec:signal}). Shaping takes about $1/8$ of the shaper's 80-epoch budget, equivalent to 10 epochs without an interface. We then freeze the interface. This keeps the coordinates fixed as we update the model and compute an exponential moving average (EMA) of its weights (\S\ref{sec:probe}). %

We use two training schedules after freezing. In \emph{Continue}, the shaper keeps training. In \emph{Restart}, a new target trains from scratch. Both optimize $\FM$ in the frozen coordinates.

We call the linear interface CALI when the shaper is wide. In \emph{transfer}, a new target trains on CALI (Algorithm~\ref{alg:cali}). For a narrow target, the \emph{self-shaped} control changes only the shaper, which now has the same width as the target.

\begin{algorithm}[t]
\caption{CALI}
\label{alg:cali}
\begin{algorithmic}[1]
\Require frozen tokenizer $(E,G)$; wide shaper $v_\phi$; target $v_\theta$; shaping steps $K$
\State $H\gets0$ \Comment{$S=I$}
\For{$k=1,\dots,K$} \Comment{$\approx1/8$ of the shaper's budget}
  \State draw $z=E(x)$, $y$, $t$, $\epsilon$;\; $a\gets\mu+(z-\mu)S$
  \State $e\gets v_\phi((1-t)a+t\epsilon,t,y)-(\epsilon-a)$
  \State step $\phi$ on $\FM$;\; step $H$ on $\FM+\lambda\Lref$
\EndFor
\State freeze $S$; precompute $S$ and $S^{-1}$
\State train a new $v_\theta$ from scratch on $a=\mu+(z-\mu)S$ with $\FM$
\State sample $\tilde a$ with $v_\theta$; decode $G(\mu+(\tilde a-\mu)S^{-1})$
\end{algorithmic}
\end{algorithm}

\begin{table*}[t]
\centering\footnotesize\setlength{\tabcolsep}{4pt}
\caption{Generation on RAE-DINOv2 at 80 compute-equivalent epochs. DiT-B continues on its frozen interface within the original budget. Both DiT-S interface rows per block train a new model from scratch with equal target compute, excluding shaping (\S\ref{sec:transfer}). All results use EMA weights. Only the guided FID column uses classifier-free guidance, with scale $s$ selected per row (Table~\ref{tab:guided}). Lower FID and sFID and higher IS, precision and recall are better. Bold marks the best result per model and prediction target.}
\label{tab:main}
\begin{tabularx}{\linewidth}{@{}l>{\raggedright\arraybackslash}Xllrrrrrr@{}}
\toprule
 & & & & \multicolumn{2}{c}{FID-50K} & & & & \\
\cmidrule(lr){5-6}
Model & Interface & Shaper & Schedule & No guidance & Guided ($s$) & sFID & IS & Precision & Recall\\
\midrule
\multicolumn{10}{@{}l}{\emph{Velocity prediction}}\\
DiT-B & Baseline & --- & --- & 22.94 & 11.21 (3) & 19.64 & 83.57 & .647 & .459\\ %
 & CALI $\SB$ & DiT-B & Continue & \textbf{20.81} & \textbf{10.00} (3) & \textbf{18.95} & \textbf{85.93} & \textbf{.665} & \textbf{.479}\\ %
\addlinespace
DiT-S & Baseline & --- & --- & 56.84 & 30.23 (4) & 35.32 & 32.78 & .443 & .365\\ %
 & Self-shaped $\Ss$ & DiT-S & Restart & 55.65 & 26.71 (4) & 36.12 & 32.62 & .468 & .378\\ %
 & CALI $\SB$ & DiT-B & Restart & \textbf{43.34} & \textbf{20.68} (4) & \textbf{30.54} & \textbf{42.33} & \textbf{.516} & \textbf{.404}\\ %
\midrule
\multicolumn{10}{@{}l}{\emph{$x$-prediction}}\\
DiT-B & Baseline & --- & --- & 7.30 & 5.91 (1.5) & 11.49 & \textbf{149.78} & \textbf{.788} & .519\\ %
 & CALI $\SBx$ & DiT-B & Continue & \textbf{7.07} & \textbf{5.54} (1.5) & \textbf{10.17} & 142.91 & .786 & \textbf{.520}\\ %
\addlinespace
DiT-S & Baseline & --- & --- & 27.32 & 20.55 (3) & 20.57 & 63.78 & .579 & .431\\ %
 & Self-shaped $\Ssx$ & DiT-S & Restart & 25.36 & 16.81 (3) & 19.29 & 67.55 & .603 & \textbf{.449}\\ %
 & CALI $\SBx$ & DiT-B & Restart & \textbf{22.82} & \textbf{15.26} (3) & \textbf{18.22} & \textbf{72.36} & \textbf{.619} & .448\\ %
\bottomrule
\end{tabularx}
\end{table*}

\section{Experimental setup}
\label{sec:setup}
We use class-conditional $256\times256$ generation on ImageNet-1K~\citep{deng2009imagenet}. The main setting uses RAE with a DINOv2-B encoder (RAE-DINOv2); \S\ref{sec:improve} also uses RAE with an MAE-B encoder (RAE-MAE)~\citep{zheng2026rae,oquab2024dinov2,he2022mae}. Both use their released assets and normalization statistics, and the latent tensors are $256\times768$. The generative models are LightningDiT-S/1 (DiT-S, about 34M parameters, width 384, 12 layers), LightningDiT-B/1 (DiT-B, about 132M, width 768, 12 layers) and LightningDiT-L/1 (DiT-L, about 460M, width 1024, 24 layers), with patch size 1. DiT-S is thus narrow, and DiT-B and DiT-L are wide. All groups share the same cropping, optimizer and sampler recipe (\ref{app:setup}). On RAE-DINOv2, we denote the linear interfaces shaped by DiT-B, DiT-S and DiT-L as $\SB$, $\Ss$ and $\SL$, and those shaped by DiT-B and DiT-S under $x$-prediction as $\SBx$ and $\Ssx$. %

\paragraph{Baselines} Each model with an interface is compared with a baseline that trains the same generative model without an interface, under the same output parameterization and recipe. Under $x$-prediction, this baseline uses the parameterization of RiT and Diffusibility~\citep{rit,diffusibility}.

\paragraph{Budgets} For comparisons within one model, the unit of compute is the FLOPs of one epoch of training that model without an interface. The budget is 80 such compute-equivalent epochs, and the total training FLOPs include the generative model and interface operations, excluding the frozen encoder. When we compare shapers for a new target, we hold the target budget fixed and account for shaping separately (\S\ref{sec:transfer}).

\paragraph{Evaluation} FID~\citep{heusel2017fid} uses fixed ImageNet reference statistics. FID-50K uses 50 images per class and EMA weights unless marked raw; FID-10K uses 10 images per class. Samples are drawn without classifier-free guidance unless marked as guided (\ref{app:setup}).

\paragraph{Measurements of the mechanism} We compare all models along the same principal directions $q_i$ of the training-latent covariance $\Sigma_z$. We order them by decreasing variance and group them into 12 bands of 64. The first six bands define the 384 content directions. These directions are fixed, whereas each model learns its own output subspace (\S\ref{sec:floor}). Unless stated otherwise, we analyze the raw weights of the DiT-S checkpoints in Table~\ref{tab:main} at the end of training (\ref{app:setup}).
\section{Learned latent coordinate adaptation}
\label{sec:learn}
We ask whether DiT-B can improve the quality of its own samples by learning the coordinates of a frozen tokenizer.

\subsection{Learned coordinates improve generative learning}
\label{sec:improve}
\begin{figure}[t]
\centering
\includegraphics{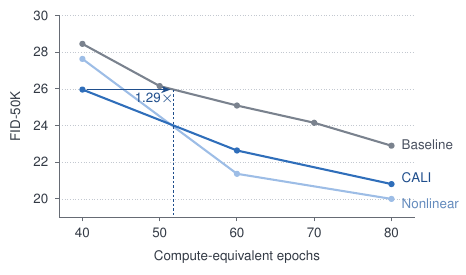}
\caption{FID-50K of DiT-B over training (lower is better). Compute-equivalent epochs are converted from total training FLOPs, including interface shaping. Each point uses a restarted EMA, and the baseline restarts its EMA at the corresponding progress. The nonlinear interface follows the same training schedule as CALI (Table~\ref{tab:design}, row 4). The arrow marks the baseline compute needed to match CALI at epoch 40, estimated by linear interpolation.}
\label{fig:curves}
\end{figure}

Under velocity prediction, CALI lowers DiT-B's FID-50K from 22.94 to 20.81 at equal total training compute, including shaping (Table~\ref{tab:main}). With CALI, DiT-B reaches 25.96 after 40 compute-equivalent epochs. The baseline needs about $1.29\times$ as much compute to match this score (Fig.~\ref{fig:curves}). %

On RAE-MAE, we shape a new interface using the same DiT-B training recipe. CALI lowers raw-weight FID-10K by 4.82 at epoch 40 and by 6.84 at epoch 60. Final raw-weight FID-50K is similar with and without CALI (45.45 and 45.80). The larger gap in EMA FID-50K (Table~\ref{tab:design}) arises mainly because the baseline's EMA score worsens after epoch 60. %

\begin{figure*}[tp]
\centering
\includegraphics{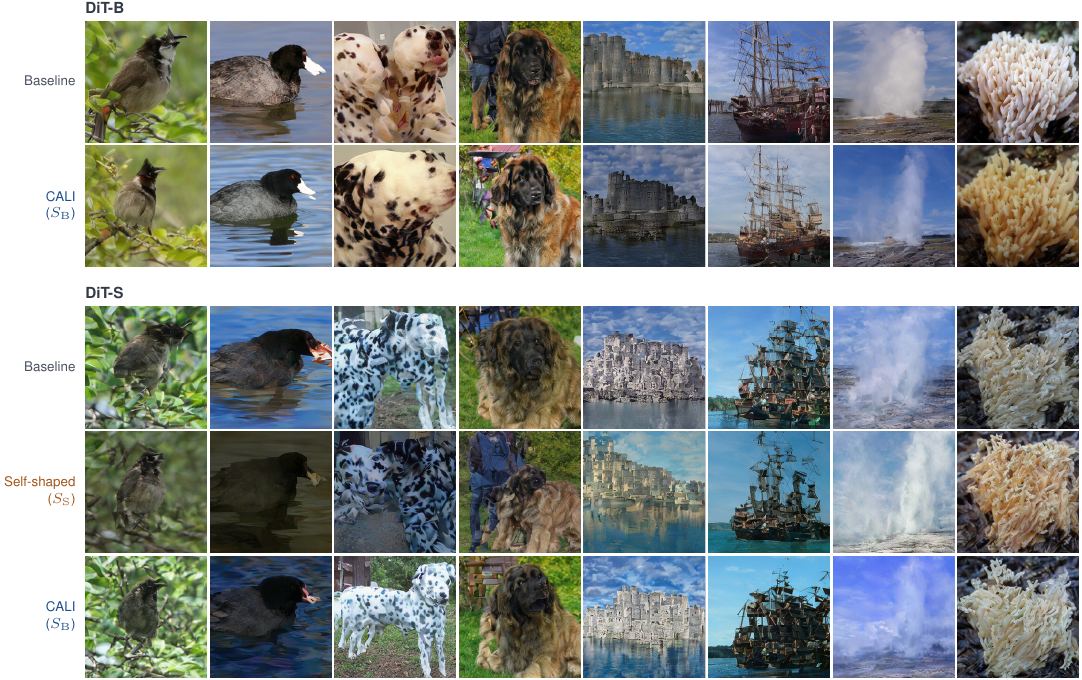}
\caption{Paired samples under velocity prediction. We use the final EMA checkpoints from Table~\ref{tab:main} and classifier-free guidance at $s=4$ throughout. DiT-B continues on its own frozen interface. Both adapted DiT-S models train from scratch, one on $\Ss$ and one on $\SB$. Each column shares the same class and initial noise across rows. Columns come from one sample per class for all 1,000 classes. We ranked the classes by the smallest Inception-v3 probability of the class among their ten samples in this figure and Fig.~\ref{fig:samples-x}, and chose the eight columns (bulbul, American coot, Dalmatian, Leonberg, castle, pirate ship, geyser, coral fungus) from the top 50. Fig.~\ref{fig:samples-x} uses the same classes and noises under $x$-prediction.}
\label{fig:samples}
\end{figure*}

RJF and $x$-prediction~\citep{rjf,rit,diffusibility} are closely related: both remove the same term from the velocity the network must predict~\citep{ldlp}. We therefore test whether coordinate adaptation still helps state-of-the-art $x$-prediction. On RAE-DINOv2, adding $\SBx$ lowers DiT-B's FID-50K from 7.30 to 7.07 (Table~\ref{tab:main}). Figs.~\ref{fig:samples} and~\ref{fig:samples-x} show samples under both parameterizations. %

\begin{table*}[t]
\centering\footnotesize\setlength{\tabcolsep}{4pt}
\caption{Learning coordinates with DiT-B under velocity prediction. All rows use the same total training compute, including shaping even when a new DiT-B restarts in row 5. Rows 2 and 3 compare objectives, 3 and 4 test freezing, 4 and 5 test reuse, and 4 and 6 compare interface forms. Use raw FID-10K for the objective comparison because the EMA used for FID-50K fails in row 3. Size counts effective parameters. Bold marks the lowest FID in each block. See Tables~\ref{tab:main} and~\ref{tab:full} for the other metrics.} %
\label{tab:design}
\begin{tabularx}{\linewidth}{@{}cll>{\raggedright\arraybackslash}Xrrr@{}}
\toprule
\# & Interface & Objective & Schedule & Interface size & FID-10K & FID-50K\\
\midrule
\multicolumn{7}{@{}l}{\emph{RAE-DINOv2}}\\
1 & Baseline & --- & --- & 0 & 29.21 & 22.94\\ %
2 & Nonlinear & Generative loss & Joint & 8.87M & 71.81 & 71.02\\ %
3 & Nonlinear & Reference space & Joint & 8.87M & 25.93 & 195.85\\ %
4 & Nonlinear & Reference space & Shape, freeze, continue & 8.87M & 25.53 & \textbf{20.00}\\ %
5 & Nonlinear & Reference space & Shape, freeze, restart & 8.87M & 26.66 & 20.65\\ %
6 & Linear (CALI) & Reference space & Shape, freeze, continue & 295K & \textbf{24.55} & 20.81\\ %
\midrule
\multicolumn{7}{@{}l}{\emph{RAE-MAE}}\\
7 & Baseline & --- & --- & 0 & 48.51 & 51.95\\ %
8 & Linear (CALI) & Reference space & Shape, freeze, continue & 295K & \textbf{47.82} & \textbf{44.52}\\ %
\bottomrule
\end{tabularx}
\end{table*}

\subsection{Measuring error in fixed coordinates}
\label{sec:objective}
Can the generative loss alone guide coordinate learning? We train an invertible nonlinear interface jointly with DiT-B throughout the budget. At compute-equivalent epoch 20, the upper bound on validation negative log-likelihood is lower by 0.30 nats per dimension than without an interface. At the same checkpoint, raw-weight FID-10K worsens from 41.24 to 97.38. The interface can improve the bound while making the decoded samples worse. %

Adding the reference term of Eq.~\eqref{eq:reference} lowers the final raw-weight FID-10K from 71.81 to 25.93, compared with 29.21 for the baseline (Table~\ref{tab:design}, rows 1--3). Detaching the network output instead of the error preserves the reference term's value but changes its gradient and gives 39.22 (Fig.~\ref{fig:joint}). %

\subsection{The nonlinear interface learns mainly a linear stretch}
\label{sec:probe}
With the reference term, the nonlinear interface learns approximately a per-token linear stretch, and the rest of its change is drift. We take four snapshots of the interface trained jointly throughout (steps in \ref{app:setup}). On all tokens of 384 validation images, an affine transform of the input tokens fits the output of each snapshot with $R^2$ of 0.986--0.991. The first snapshot is taken where rows 4 and 5 of Table~\ref{tab:design} freeze the interface. By then the stretch already favors high-variance directions almost as strongly as at the last snapshot. Between later adjacent snapshots, the output change consists of rotation (91\%--95\%), mean shift (4\%--8\%), and metric and nonlinear parts (about 1\% each). %

The stretch thus forms early in shaping, and the later rotation and mean shift keep the coordinates moving. The EMA then averages weights trained in different coordinates and, under joint training throughout, fails with an FID-50K of 195.85 (row 3). If the interface is instead frozen after about 10 epochs of compute and the same DiT-B continues training, the FID-50K is 20.00 (row 4). Freezing keeps the stretch and stops the drift. %

A linear interface can learn this stretch directly. The affine approximation $a\approx zW+b$ contains an output rotation, which the first and last linear layers of the generative model can absorb. We therefore take the SPD factor $\tilde S$ of the polar decomposition $W=\tilde SQ$ and use its gain $q_i^\top\tilde Sq_i$ (\S\ref{sec:interface}) along each principal direction $q_i$ of the latent covariance. The gains of the frozen nonlinear interface increase with variance (Spearman correlation 0.967), and so do those of $\SB$, the linear interface of Eq.~\eqref{eq:linear} shaped by DiT-B. The linear interface has about $1/30$ of the effective parameters of the nonlinear one. It reaches an FID-50K of 20.81, compared with 20.00 for the nonlinear interface continued in the same way, and retains most of the improvement over the baseline (rows 1, 4, 6). %

This simplification also lets us ask which errors shape the coordinates. We can compare the directional gains of a learned stretch directly with those of $S^\star$ from the shaper's error (\S\ref{sec:linear}).

\subsection{Frozen coordinates are detachable}
\label{sec:detach}
Do the coordinates remain useful once we discard the model weights learned during shaping? We allocate the same total compute to two training schedules. After shaping the nonlinear interface, we freeze it and spend the remaining budget either training a new DiT-B or continuing the original one. The new DiT-B reaches an FID-50K of 20.65, close to 20.00 for the original model (Table~\ref{tab:design}, rows 4 and 5). Both improve on the baseline of 22.94. Freezing thus lets one model shape the coordinates and another use them. %

\section{Cross-capacity coordinate transfer}
\label{sec:transfer}
DiT-B benefits from its own coordinates. Should DiT-S also use coordinates shaped by a model of its own size? We freeze two interfaces, one shaped by DiT-S and the other by DiT-B. On each interface we train a fresh DiT-S from the same initialization, with the same data order and training compute.

\begin{figure}[tp]
\centering
\includegraphics{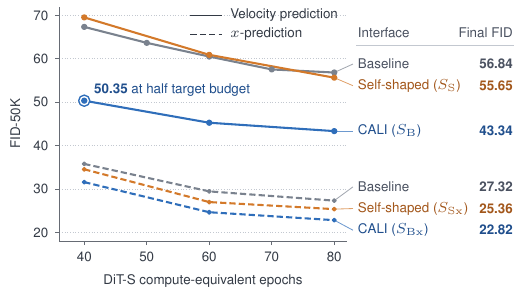}
\caption{The same DiT-S target trained in three coordinate systems. Solid lines show velocity prediction and dashed lines show $x$-prediction. The ring marks CALI halfway through the target budget under velocity prediction. Intermediate FID-50K values use a restarted EMA and final values use the EMA of Table~\ref{tab:main}. Lower is better.}
\label{fig:dits}
\end{figure}

Under velocity prediction, DiT-S reaches an FID-50K of 55.65 on its self-shaped interface $\Ss$, compared with 56.84 for the baseline. On $\SB$ from DiT-B, it reaches 43.34 (Table~\ref{tab:main}). The difference emerges early. At 40 compute-equivalent epochs, halfway through the target budget, DiT-S on $\SB$ already reaches 50.35, below the final FID of both alternatives (Fig.~\ref{fig:dits}). %

{\clubpenalty=10000 Does the advantage persist under $x$-prediction? Predicting clean latents improves the baseline to 27.32 and self-shaping brings it to 25.36. Transferring $\SBx$ from DiT-B lowers FID-50K further to 22.82. The advantage of the wide shaper is smaller but persists across the learning curve. Under both parameterizations, it also holds with raw weights and with classifier-free guidance (Tables~\ref{tab:full} and~\ref{tab:guided}). %
\par}

DiT-S can reuse a frozen interface from an ongoing DiT-B run. Applying it adds less than 1\% to the compute per DiT-S step. Shaping it solely for DiT-S costs 46.7\% of the target budget. After 40 DiT-S epochs (77.4 compute-equivalent epochs including shaping), CALI beats the 80-epoch baseline only under velocity prediction (\ref{app:more}). %

\section{Capacity-induced misalignment of adaptation signals}
\label{sec:mechanism}
Why does a new DiT-S learn better on $\SB$ than on $\Ss$? We first separate the errors imposed by limited output width from those within the output subspace. We then examine the effect of the width constraint on decoding and compare the directions stretched by the two shapers.

\begin{table*}[t]
\centering\footnotesize\setlength{\tabcolsep}{4.5pt}
\caption{DiT-S at the end of training (raw weights). Variance captured is relative to the best 384-dimensional subspace in $a$. Projection error is the normalized energy of the projection residual along the top 384 principal directions in $z$ (\ref{app:setup}). The width floor is a fraction of the loss in $a$. We report mean squared error per dimension in $z$ for the full error and its component inside the output subspace. Oracle decoding keeps the true inside component and samples the rest (\S\ref{sec:oracle}). Bold marks the lowest FID in each block.}
\label{tab:floor}
\begin{tabularx}{\linewidth}{@{}>{\raggedright\arraybackslash}Xrrrrrrr@{}}
\toprule
 & \multicolumn{2}{c}{Output subspace (\%)} & Loss in $a$ (\%) & \multicolumn{2}{c}{Error in $z$} & \multicolumn{2}{c}{FID-10K}\\
\cmidrule(lr){2-3}\cmidrule(lr){4-4}\cmidrule(lr){5-6}\cmidrule(l){7-8}
DiT-S interface & Variance captured & Top-384 projection error & Width floor & Total & Inside subspace & Oracle & Samples\\
\midrule
Reconstruction (reference) & --- & --- & --- & --- & --- & 4.47 & ---\\ %
\multicolumn{8}{@{}l}{\emph{Velocity prediction}}\\
Baseline & 96.6 & 6.9 & 68.9 & 1.124 & .352 & 10.83 & 56.26\\ %
Self-shaped $\Ss$, restart & 93.2 & 12.1 & 68.4 & 1.223 & .378 & 8.71 & 56.37\\ %
CALI $\SB$, restart & 97.6 & 4.7 & 64.5 & 1.169 & .342 & \textbf{7.95} & \textbf{47.55}\\ %
\multicolumn{8}{@{}l}{\emph{$x$-prediction}}\\
Baseline & 99.1 & 2.5 & 57.3 & .727 & .317 & 5.23 & 32.54\\ %
CALI $\SBx$, restart & 99.4 & 1.9 & 50.6 & .703 & .301 & \textbf{5.00} & \textbf{28.28}\\ %
\bottomrule
\end{tabularx}
\end{table*}

\begin{figure*}[t]
\centering
\includegraphics[width=\linewidth]{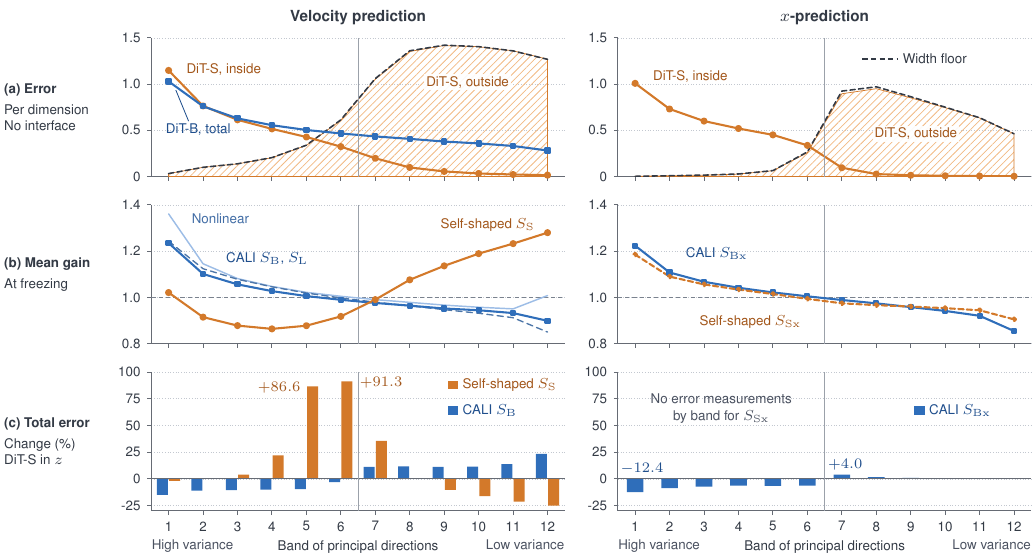}
\caption{How the choice of shaper affects DiT-S. Both columns use the same bands of 64 principal directions in $z$. The vertical line marks the first 384 directions. \textbf{(a)} Without an interface, DiT-S has errors inside its output subspace (orange line) and outside it (hatching). Dashes show the width floor. Blue shows the total error of DiT-B under velocity prediction. \textbf{(b)} Mean gain $q_i^\top S q_i$ at freezing. Values above one indicate stretching. Thin lines show $\SL$ (dashed) and the affine fit to the nonlinear interface (light blue). \textbf{(c)} Change in the total error of DiT-S in $z$ relative to the corresponding baseline. Rows (a) and (c) use raw weights at epoch 80.}
\label{fig:mechanism}
\end{figure*}

\subsection{Limited width sets an error floor}
\label{sec:floor}
The last layer of the generative model maps each token's hidden state $h\in\mathbb R^{d}$ to $o=hW_o^\top+b_o\in\mathbb R^D$. When the width $d$ is below $D$, every output token lies in the affine subspace $b_o+\col(W_o)$, whose dimension is at most $d$; we call it the output subspace. Let $P$ be the orthogonal projector onto $\col(W_o)$ and $\Pp=I-P$. Outside the subspace, the network outputs the constant $b_o\Pp$ for every input, so the outside part of the error cannot fall below the variance of the target there. Under velocity prediction, the target is $\epsilon-a$; under $x$-prediction, for $t\ge0.05$, the error is $(a-\hat a)/t$. Let $\Sigma_a$ be the token covariance in interface coordinates. Ignoring the rare clamp at $t<0.05$ for the moment, the outside error per dimension, $\frac{1}{ND}\mathbb E\|e\Pp\|_F^2$, is then at least
\begin{equation}
 F_v=\frac1D\tr\!\big(\Pp(I+\Sigma_a)\Pp\big),\qquad
 F_x=\frac{\bar w}{D}\tr\!\big(\Pp\Sigma_a\Pp\big),
 \label{eq:floor}
\end{equation}
where $\bar w=\mathbb E[t^{-2}]$. We call this lower bound for a given subspace the \emph{width floor}. The identity matrix in $F_v$ comes from the noise in the velocity target. Predicting clean latents removes this term, leaving the time-weighted variance of the data outside the subspace. We include the clamp in all numerical estimates (\ref{app:floor}).

The measured outside error is within 2\% of this floor for all five checkpoints in Table~\ref{tab:floor}. Their learned subspaces capture 93.2\% to 99.4\% of the variance captured by the best 384-dimensional subspace. Much of the outside error falls in low-variance directions (Fig.~\ref{fig:mechanism}a). The floor accounts for 64\% to 69\% of the loss under velocity prediction and 51\% to 57\% under $x$-prediction. %

We can estimate the size of this error even before training. Choosing the top $d$ principal directions of $\Sigma_a$ minimizes Eq.~\eqref{eq:floor} over all output subspaces of width $d$~\citep{zheng2026rae}. For DiT-S without an interface, the minimum is 0.748 per dimension under velocity prediction and 0.405 under $x$-prediction. The corresponding measured errors after training are 0.773 and 0.410. %

\subsection{What does the width floor cost at decoding?}
\label{sec:oracle}
To isolate the effect of the output constraint, we replace the components of a real validation latent outside the output subspace with the values produced there by the sampler. We retain the true components inside the subspace. Under velocity prediction the replacement is the initial noise shifted by a constant. Under $x$-prediction it is nearly constant (\ref{app:floor}). We decode these hybrid latents and call the resulting FID-10K the \emph{oracle decoding FID}.

For DiT-S without an interface, this replacement raises FID-10K from 4.47 for reconstructions to 10.83 under velocity prediction. Actual samples from the same checkpoint score 56.26 (Table~\ref{tab:floor}). With $x$-prediction the oracle stays even closer to reconstruction at 5.23, while the samples score 32.54. The output constraint alone leaves much of the gap to actual generation unexplained. %

Self-shaping makes the distinction particularly clear. Under velocity prediction, the oracle FID improves from 10.83 to 8.71 on $\Ss$, yet sample FID barely changes, from 56.26 to 56.37. The dominant component of the training loss need not be the dominant bottleneck of generation quality. %

\subsection{How velocity errors guide self-shaping}
\label{sec:misalign}
The reference term responds to prediction errors regardless of their effect on decoded images. Under velocity prediction, DiT-S cannot predict the noise outside its output subspace. Much of the resulting error falls along low-variance directions (Fig.~\ref{fig:mechanism}a).

The reference term therefore favors stretching these low-variance directions (\S\ref{sec:linear}, \ref{app:optimum}). The learned interface follows this pattern (Fig.~\ref{fig:mechanism}b). At freezing, the gains of $\Ss$ have a Spearman correlation of 0.922 with those of $S^\star$ and $-0.780$ with latent variance. %

\subsection{Where do DiT-B and DiT-S make their largest errors?}
\label{sec:wide}
DiT-B has a full-rank output layer and hence no width floor. Under velocity prediction, its total error follows the same pattern as the error \emph{inside} the output subspace of DiT-S (Fig.~\ref{fig:mechanism}a). Both decrease as variance falls across the 12 bands (Spearman 1.0 for each). The error per dimension drops from 1.03 to 0.28 for DiT-B and from 1.15 to 0.016 for DiT-S. %

The reference term uses each model's full error, including the part outside the output subspace for DiT-S. We compute $S^\star$ from the errors of both models trained without an interface. At 10 and 80 epochs, its gains correlate positively with variance for DiT-B and negatively for DiT-S (\ref{app:setup}). %

The learned coordinates reflect this difference. DiT-B stretches high-variance directions most. At freezing, the gains of $\SB$ have a Spearman correlation of 0.998 with those of DiT-B's $S^\star$. Rank correlations are at least 0.996 among $\SB$, $\SBx$ and $\SL$, and 0.968 between $\SB$ and the nonlinear interface (Fig.~\ref{fig:mechanism}b). %

\subsection{What changes for a new DiT-S?}
\label{sec:coverage}
\emph{Coverage.} We return to the two DiT-S models in \S\ref{sec:transfer}. Under velocity prediction, the output subspace learned on $\SB$ captures more variation along content directions. Switching from $\Ss$ to $\SB$ lowers the top-384 projection error from 12.1\% to 4.7\%, compared with 6.9\% without an interface (Table~\ref{tab:floor}). %

{\clubpenalties 3 10000 10000 0 \emph{Prediction within the subspace.} Both $\SB$ and $\SBx$ increase the average loss weight in the first five bands (\S\ref{sec:interface}). Because noise in $a$ stays isotropic, the signal-to-noise ratio also rises along stretched directions. This changes the conditional variance of the target given the noisy input, which affects even an optimal predictor's error. %
\par}

We project each model's error onto its output subspace and map it back to $z$. Under velocity prediction, the mean squared error per dimension falls from 0.378 on $\Ss$ to 0.342 on $\SB$, compared with 0.352 without an interface. Relative to this baseline, $\SB$ lowers the inside error by 12.6\% in the highest-variance band but raises it in bands 3--6. %

\emph{Total error.} Yet CALI lowers total error in all six content bands relative to the same baseline (Fig.~\ref{fig:mechanism}c). Self-shaping raises it sharply in bands 5 and 6. The six-band mean in $z$ falls from 1.206 on $\Ss$ to 0.825 on $\SB$. Most of the drop from baseline (0.919) to CALI comes from the component outside the output subspace (\ref{app:setup}). %

In the remaining bands, $\SB^{-1}$ amplifies the noise DiT-S cannot predict. With CALI, the overall mean error rises from 1.124 to 1.169, yet sample FID-10K improves from 56.26 to 47.55. %

Under $x$-prediction, $\SBx$ lowers the mean inside error from 0.317 to 0.301 and the first-band inside error by 11.3\% relative to the no-interface baseline. Total error changes little in the low-variance bands. %

\subsection{When does a wider shaper help?}
\label{sec:gap}
\begin{figure}[tp]
\centering
\includegraphics[width=\linewidth]{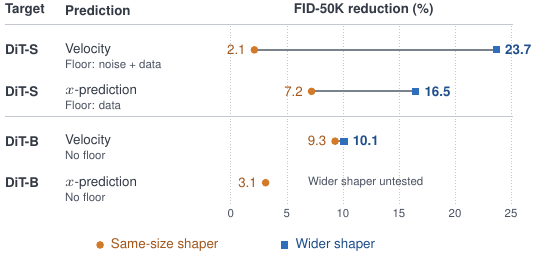}
\caption{Reduction in unguided FID-50K relative to each target's baseline at the same target training budget. Larger is better. Gray text lists the terms in Eq.~\eqref{eq:floor}. Each DiT-S is a new model trained on a frozen interface. DiT-B with a same-size shaper continues training after shaping, whereas DiT-B on $\SL$ is a new model. We did not train a DiT-L shaper under $x$-prediction.}
\label{fig:gaps}
\end{figure}

Under velocity prediction, switching from a DiT-S to a DiT-B shaper raises the FID reduction for a new DiT-S from 2.1\% to 23.7\% (Fig.~\ref{fig:gaps}). How much of an advantage remains when the width floor changes? %

\emph{Changing the prediction target.} For DiT-S, $x$-prediction removes the noise term in Eq.~\eqref{eq:floor}. The floor still accounts for 57.3\% of baseline loss, but the outside error peaks in band 8 and falls toward the lowest-variance bands (Fig.~\ref{fig:mechanism}a). DiT-S now stretches high-variance directions too. The gains of $\Ssx$ and $\SBx$ have nearly identical ranks (Spearman 0.9995), although the stretch is milder on $\Ssx$ (Fig.~\ref{fig:mechanism}b). Self-shaping lowers FID by 7.2\% and transfer by 16.5\%. The wider shaper retains a smaller advantage even with nearly identical gain rankings. %

\emph{Changing model width.} DiT-B already spans the token dimension. Learning its own coordinates helps, but further widening the shaper makes little difference. FID-50K is 20.81 for DiT-B continued on $\SB$ and 20.63 for a new DiT-B on $\SL$. This comparison also changes the training schedule. %

\section{Discussion}
\label{sec:discussion}
\paragraph{Coordinates as a reusable interface} A frozen tokenizer fixes the latent representation and reconstruction of each image. It still leaves a choice of coordinates for learning. An invertible interface lets us optimize that choice once and reuse it across models.

\paragraph{What prediction errors tell us} A model's errors are an attractive signal for adapting its coordinates because they show where prediction is difficult. They can mislead in two ways. When the error is measured in coordinates set by the interface, the interface itself can lower it while the samples get worse (\S\ref{sec:objective}). When it is measured in tokenizer coordinates, most of the error of a narrow model lies outside its output subspace, where it matters little for the samples (\S\ref{sec:oracle}). Whether prediction error is a useful adaptation signal thus depends on where it is measured and on the width and prediction target of the model.

\paragraph{What transfers across models} The frozen interface also serves as a probe. With the target fixed, we can change the shaper, compare the gains of each interface with the errors of its shaper, and train the same target in both coordinate systems. This comparison shows why a wider model can help a narrower one (\S\ref{sec:mechanism}). Only the coordinates pass between the models: DiT-S trains on real latents and requires no DiT-B evaluations during training or sampling.

\paragraph{Relation to changes in the generator} Both $x$-prediction and RJF relieve the network of predicting the part of the velocity proportional to its input~\citep{rjf,rit,diffusibility,ldlp}. For $t\geq 0.05$, the noise in $a_t/t$ cancels the noise in the velocity target under $x$-prediction, leaving a time-weighted data error. This changes which directions DiT-S stretches for itself. Transferring the interface still helps, so coordinate adaptation complements the change in prediction target.

\section{Conclusion}
A generative model can learn latent coordinates that improve generation while preserving the reconstruction of a frozen tokenizer. Under velocity prediction, a narrow model's own interface can stretch low-variance directions where its error makes up much of the loss but matters little for the samples. CALI lets a wide model shape a reusable linear interface: with both velocity and clean-latent prediction, DiT-S generates better samples in coordinates shaped by DiT-B than in its own. The model best suited to shaping the coordinates can differ from the model that learns to generate in them.

\clearpage
\section*{CRediT authorship contribution statement}
\textbf{Shiyu Chen:} Conceptualization, Methodology, Software, Investigation, Formal analysis, Visualization, Writing -- original draft. \textbf{Jinjia Zhou:} Supervision, Writing -- review \& editing.

\section*{Declaration of competing interest}
The authors declare that they have no known competing financial interests or personal relationships that could have appeared to influence the work reported in this paper.

\section*{Data availability}
The archive at \mbox{\url{https://github.com/CyrilCsy/CALI}} contains the numerical results for the tables and plots, six frozen linear interfaces, and reference code for shaping and applying them. ImageNet~\citep{deng2009imagenet} and the pretrained RAE models~\citep{zheng2026rae} are available from their original providers.

\section*{Funding}
This research did not receive any specific grant from funding agencies in the public, commercial, or not-for-profit sectors.

\appendix
\section{Implementation and evaluation details}
\label{app:setup}
\paragraph{Data and models} ImageNet training images use the ADM center crop with random horizontal flips. RAE-DINOv2 uses DINOv2-B with registers, removes the affine parameters of the final LayerNorm, keeps the image patch tokens, and applies the asset's per-position, per-channel normalization. The decoder is the released ViT-XL. RAE-MAE uses the released MAE-B encoder and the corresponding noise-augmented ViT-XL decoder. DiT-S, DiT-B and DiT-L have widths 384, 768 and 1024, depths 12, 12 and 24, and 6, 12 and 16 attention heads. All three use SwiGLU, rotary and absolute position embeddings, RMSNorm, QK normalization, and a class-dropout rate of $0.1$. %

\paragraph{Nonlinear interface} It consists of 4 gated additive coupling blocks with determinant-one LU channel layers in between. Each block splits the channels into two halves. One half receives an additive update from a cross-token attention function (with 2D position encodings), and the other half receives one from a per-token MLP. The gates are initialized to zero per channel, so the interface is exactly the identity at initialization. It has 8,870,400 effective parameters. Interface computation uses FP32, and the round-trip error is at FP32 precision. The snapshots of \S\ref{sec:probe} are taken at steps 10,185, 20,369, 40,739 and 60,000 of joint training throughout; the first is the freezing point of rows 4 and 5 of Table~\ref{tab:design}. For each snapshot, we fit $zW+b$ and regress $\log\|q_i^\top W\|^2$ on $\log\lambda_i$, using the eigenpairs of the validation-token covariance for this diagnostic. The slope measures how strongly the stretch favors high-variance directions. %
\paragraph{Interface optimization} For CALI we optimize a dense $D\times D$ matrix $R$, setting $H=(R+R^\top)/2$ in Eq.~\eqref{eq:linear}. We estimate $\mu$ on the same training tokens used for the principal directions. For the nonlinear control in \S\ref{sec:objective}, we replace $a-t\,\sg(e)$ in Eq.~\eqref{eq:reference} by $a_t-t\,\sg(v_\theta)$. The two expressions have the same value, but the gradient through the direct dependence on $a$ has coefficient $1$ in the former and $1-t$ in the latter. %
For the gains in \S\ref{sec:probe} and \S\ref{sec:wide}, the principal directions $q_i$ come from the covariance of all tokens of the first 20 training images per class. The affine approximation is fit by least squares on the same tokens and explains 98.7\% of the variance of the interface output on one validation image per class. Its matrix has $|\det W|^{1/D}=1.023$, and the gains are reported as fitted. %

\paragraph{Errors and optimal stretches} We accumulate $\Sigma_e$ over 10 validation images per class, with two draws of $(t,\epsilon)$ per image from the training distribution of $t$, with label dropout, and with the raw weights of the checkpoint. For \S\ref{sec:misalign} and \S\ref{sec:wide}, the checkpoints are the freezing points of the shapers; DiT-B without an interface at 10 and 80 training epochs; and DiT-S without an interface at 10 and 80 epochs with velocity prediction and at 80 epochs with $x$-prediction. Estimates from the two halves of the images give gain rankings whose Spearman correlations with each other are at least 0.998. For DiT-S without an interface, the gains of $S^\star$ have Spearman correlations of 0.880 with $\Ss$ and $-0.636$ with $\SB$ at epoch 80, and of 0.861 and $-0.484$ at epoch 10. For DiT-B without an interface, the correlation with $\SB$ is 0.996 at epoch 10 and 0.997 at epoch 80. Under $x$-prediction, the gains of the $S^\star$ of DiT-S at epoch 80 have Spearman correlations of 0.145 with $\SB$ and 0.217 with $\Ss$. %
At the freezing point under $x$-prediction, the gain correlation of $\Ssx$ with its own $S^\star$ is 0.602. The mean gains of $\Ssx$ and $\SBx$ are 1.108 and 1.130 over the first 200 directions and 0.935 and 0.908 over the last 200. %

\paragraph{Output subspace and oracle decoding} For \S\ref{sec:mechanism}, $W_o$ and $b_o$ are read from the last layer of each DiT-S checkpoint; the subspaces of the raw and EMA weights coincide to an overlap of at least 0.9993. For $Q=[q_1,\ldots,q_{384}]$, the top-384 projection error in Table~\ref{tab:floor} is
\[
  \ell_{\mathrm{top}}=
  \frac{\tr(Q^\top S^{-1}\Pp\Sigma_a\Pp S^{-1}Q)}
       {\tr(Q^\top\Sigma_z Q)}.
\]
We project in $a$, map the excluded component back to $z$ and measure its energy in the top directions relative to their original variance. %
The error energies in Fig.~\ref{fig:mechanism}(a) are the diagonal of $P\Sigma_eP$ and $\Pp\Sigma_e\Pp$ in the basis $q_i$, averaged over each band. For Fig.~\ref{fig:mechanism}(c) and Table~\ref{tab:floor}, the error is mapped back to $z$ as $eS^{-1}$. We normalize both the total and inside energies by $D$. In \S\ref{sec:coverage}, the second moments of the mapped inside and outside components are $S^{-1}P\Sigma_ePS^{-1}$ and $S^{-1}\Pp\Sigma_e\Pp S^{-1}$, and the remainder consists of their cross terms. %

For $\SB$ under velocity prediction, the reduction in total error over bands 1--6 relative to baseline comes from the outside component (72.8\%), the inside component (9.4\%) and their cross terms. %

The floor mapped back to $z$ is $S^{-1}\Pp(A_x\Sigma_a+B_x I)\Pp S^{-1}$ under $x$-prediction (\ref{app:floor}) and $S^{-1}\Pp(I+\Sigma_a)\Pp S^{-1}$ under velocity prediction. The outside part matches this floor to within 1\% per band under velocity prediction and to within 4\% under $x$-prediction. The oracle decoding uses 10 validation images per class with one noise sample per image, shared across checkpoints. Inside the subspace, it keeps the validation latent in interface coordinates; outside, it uses the fill of \ref{app:floor}. The result is decoded through the inverse interface and the RAE decoder. If the oracle keeps the first 384 principal directions instead of the output subspace of DiT-S without an interface, its decoding FID is 5.62; the output subspace leaves out 16\% and 34\% of the variance in the fifth and sixth bands. %

\paragraph{Optimization and sampling} We use AdamW with learning rate $2\times10^{-4}$, $\beta=(0.9,0.95)$, zero weight decay, batch size 1024, gradient clipping at 1, and EMA decay $0.9999$. Interface computation uses FP32, and the forward pass of the generative model uses BF16 automatic mixed precision. Within one configuration, all groups share the same initialization, data order, and generation noise. Training times are sampled from a logit-normal$(0,1)$ truncated to $[0,0.999]$ and then shifted by $t\mapsto\alpha t/(1+(\alpha-1)t)$ with $\alpha=\sqrt{48}$. Sampling starts from noise and integrates 49 Euler steps along the released time grid. Guided sampling uses classifier-free guidance~\citep{ho2022cfg}: the network output is replaced by $u+s(c-u)$, where $c$ and $u$ are the outputs with the class label and with the null label, and the scale $s$ is the same at all steps. Under $x$-prediction, guidance acts on the predicted clean latent. For the guided FID-50K of each row of Table~\ref{tab:main}, $s$ is the value in $\{1.5,2,3,4\}$ with the lowest FID-10K, measured with EMA weights and with initial noises different from those of FID-50K (Table~\ref{tab:guided}). Evaluation reuses the fixed ADM ImageNet reference batch. %
For Inception Score (IS), we regenerate 50,000 samples with the same checkpoints and sampling seeds, apply a common random permutation to mix classes, and average over ten splits of 5,000 images. %

\paragraph{EMA and evaluation pipeline} Models continued after freezing restart their EMA at the freezing point; in learning-curve comparisons, the baseline and the frozen-interface models restart their EMA at about compute-equivalent epoch 10. Under $x$-prediction, the DiT-B baseline of Table~\ref{tab:main} restarts its EMA at compute-equivalent epoch 10, where CALI $\SBx$ is frozen; at epoch 80, this EMA differs from the one accumulated from initialization by a weight of $1.6\times10^{-4}$. On the frozen RAE-DINOv2, the evaluation pipeline gives a reconstruction FID of $0.569$; checking the pipeline with the released large-scale generative model gives an unguided FID-50K of $2.239$. %
For RAE-MAE, unguided FID-50K is 8.522. The local and released reconstruction code produce bit-identical pixels for $99.0\%$ of a small batch of samples. With the released MAE asset, reconstruction FID is 0.677 compared with 0.28 in the original report~\citep{zheng2026rae}. %
Comparisons within one tokenizer share the same released decoder and normalization statistics.

\section{Optimal stretch for a fixed second moment of the error}
\label{app:optimum}
Let $\Sigma_e\succ 0$ be fixed and $C=S^{-1}\Sigma_e S^{-1}$. Since $\det S=1$,
\begin{equation}
 \frac{1}{D}\tr C \geq (\det C)^{1/D}
 = (\det\Sigma_e)^{1/D},
\end{equation}
with equality if and only if $C=(\det\Sigma_e)^{1/D}I$. Hence the optimal stretch for Eq.~\eqref{eq:trace} alone is
\begin{equation}
 S^\star=\big(\Sigma_e/(\det\Sigma_e)^{1/D}\big)^{1/2},
\end{equation}
which stretches the directions in which the errors of the shaper are large.

Only directional differences in the error contribute to the first-order change of the reference term at the identity. For a symmetric traceless $U$ and fixed $\Sigma_e$, differentiating Eq.~\eqref{eq:trace} gives
\[
 \left.\frac{d\Lref(\exp(\tau U))}{d\tau}\right|_{\tau=0}
 =-\frac{2}{D}\tr\!\left[U\left(\Sigma_e-\frac{\tr\Sigma_e}{D}I\right)\right].
\]
The trace sets the total loss, while the anisotropic part determines this initial preference. The joint updates also include the gradient of $\FM$.

\section{Additional results}
\label{app:more}
\setcounter{table}{0}\setcounter{figure}{0}\renewcommand{\theHtable}{\thesection.\arabic{table}}\renewcommand{\theHfigure}{\thesection.\arabic{figure}}

\begin{table*}[t]
\centering\footnotesize\setlength{\tabcolsep}{4pt}
\caption{Unguided results at 80 compute-equivalent epochs. The first two blocks complete Table~\ref{tab:design} with EMA weights. The last two use raw weights for the DiT-S rows of Table~\ref{tab:main}. Bold marks the best result in each block.}
\label{tab:full}
\begin{tabularx}{\linewidth}{@{}c>{\raggedright\arraybackslash}Xrrrrr@{}}
\toprule
\# & Setting & FID-50K & sFID & IS & Precision & Recall\\
\midrule
\multicolumn{7}{@{}l}{\emph{Table~\ref{tab:design}, RAE-DINOv2, EMA weights}}\\
2 & Nonlinear, joint, generative loss & 71.02 & 30.54 & 26.49 & .347 & .346\\ %
3 & Nonlinear, joint, reference space & 195.85 & 57.81 & 4.68 & .053 & .016\\ %
4 & Nonlinear, continue & \textbf{20.00} & 18.73 & 84.20 & .665 & \textbf{.487}\\ %
5 & Nonlinear, restart & 20.65 & \textbf{18.72} & \textbf{88.55} & \textbf{.672} & .463\\ %
\midrule
\multicolumn{7}{@{}l}{\emph{Table~\ref{tab:design}, RAE-MAE, EMA weights}}\\
7 & Baseline & 51.95 & 13.98 & 29.78 & .391 & .536\\ %
8 & CALI, continue & \textbf{44.52} & \textbf{12.60} & \textbf{33.94} & \textbf{.443} & \textbf{.543}\\ %
\midrule
\multicolumn{7}{@{}l}{\emph{Table~\ref{tab:main}, DiT-S, velocity prediction, raw weights}}\\
 & Baseline & 53.80 & 31.95 & 34.89 & .448 & .362\\ %
 & Self-shaped $\Ss$, restart & 53.57 & \textbf{31.09} & 34.64 & .448 & .377\\ %
 & CALI $\SB$, restart & \textbf{45.05} & 31.33 & \textbf{41.09} & \textbf{.493} & \textbf{.403}\\ %
\midrule
\multicolumn{7}{@{}l}{\emph{Table~\ref{tab:main}, DiT-S, $x$-prediction, raw weights}}\\
 & Baseline & 29.93 & 23.19 & 57.44 & .551 & .442\\ %
 & Self-shaped $\Ssx$, restart & 27.54 & 19.18 & 62.69 & .563 & .457\\ %
 & CALI $\SBx$, restart & \textbf{25.93} & \textbf{18.07} & \textbf{64.04} & \textbf{.588} & \textbf{.468}\\ %
\bottomrule
\end{tabularx}
\end{table*}
\begin{table*}[t]
\centering\footnotesize\setlength{\tabcolsep}{3.5pt}
\caption{Classifier-free guidance with EMA weights. For each row of Table~\ref{tab:main}, we select $s$ by the lowest FID-10K and use fresh samples for the remaining metrics. Bold marks the best result per model and prediction target.}
\label{tab:guided}
\begin{tabularx}{\linewidth}{@{}l>{\raggedright\arraybackslash}Xlrrrr@{\hspace{10pt}}c@{\hspace{10pt}}rrrrr@{}}
\toprule
 & & & \multicolumn{4}{c}{FID-10K at $s=$} & & & & & & \\
\cmidrule(lr){4-7}
Model & Interface & Schedule & 1.5 & 2 & 3 & 4 & $s$ & FID-50K & sFID & IS & Precision & Recall\\
\midrule
\multicolumn{13}{@{}l}{\emph{Velocity prediction}}\\
DiT-B & Baseline & --- & 16.86 & 14.46 & 13.40 & 13.46 & 3 & 11.21 & 14.27 & 239.67 & .819 & \textbf{.253}\\ %
 & CALI $\SB$ & Continue & 14.49 & 12.43 & 12.03 & 12.36 & 3 & \textbf{10.00} & \textbf{13.38} & \textbf{261.90} & \textbf{.848} & .246\\ %
\addlinespace
DiT-S & Baseline & --- & 46.02 & 39.92 & 34.78 & 32.56 & 4 & 30.23 & 27.02 & 91.89 & .554 & \textbf{.191}\\ %
 & Self-shaped $\Ss$ & Restart & 42.15 & 35.72 & 30.60 & 28.98 & 4 & 26.71 & 24.04 & 102.11 & .587 & .161\\ %
 & CALI $\SB$ & Restart & 32.77 & 27.42 & 23.74 & 22.93 & 4 & \textbf{20.68} & \textbf{23.20} & \textbf{131.93} & \textbf{.656} & .184\\ %
\midrule
\multicolumn{13}{@{}l}{\emph{$x$-prediction}}\\
DiT-B & Baseline & --- & 8.22 & 9.49 & 10.94 & 11.27 & 1.5 & 5.91 & 9.64 & \textbf{241.06} & \textbf{.868} & .415\\ %
 & CALI $\SBx$ & Continue & 7.83 & 9.03 & 10.70 & 10.97 & 1.5 & \textbf{5.54} & \textbf{8.65} & 237.22 & \textbf{.868} & \textbf{.426}\\ %
\addlinespace
DiT-S & Baseline & --- & 24.39 & 22.99 & 22.78 & 23.71 & 3 & 20.55 & 21.17 & 112.37 & .621 & .263\\ %
 & Self-shaped $\Ssx$ & Restart & 21.55 & 19.81 & 19.30 & 19.70 & 3 & 16.81 & 18.74 & 138.02 & .675 & \textbf{.268}\\ %
 & CALI $\SBx$ & Restart & 19.22 & 17.81 & 17.63 & 18.23 & 3 & \textbf{15.26} & \textbf{18.09} & \textbf{151.84} & \textbf{.697} & \textbf{.268}\\ %
\bottomrule
\end{tabularx}
\end{table*}

\begin{figure*}[!tp]
\begin{minipage}{.485\linewidth}\centering
\includegraphics[width=.92\linewidth]{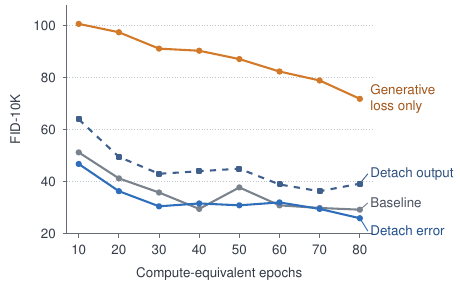}
\end{minipage}\hfill\begin{minipage}{.485\linewidth}
\caption{Joint training of DiT-B with a nonlinear interface throughout the budget. The two blue curves use the same reference loss value at a given model and interface. Stopping the gradient at the prediction error (solid) gives the direct gradient through $a$ a coefficient of $1$. Stopping it at the network output (dashed) reduces that coefficient to $1-t$ (\ref{app:setup}). The gray curve uses no interface. Points show raw-weight FID-10K at equal compute. Lower is better.}
\label{fig:joint}
\end{minipage}\end{figure*}

Table~\ref{tab:full} gives the remaining metrics for the rows of Table~\ref{tab:design} that are not in Table~\ref{tab:main}, and the raw-weight results of DiT-S. Table~\ref{tab:guided} gives the guided results for all rows of Table~\ref{tab:main}. Fig.~\ref{fig:joint} compares gradient choices during joint training. Fig.~\ref{fig:samples-x} shows samples under $x$-prediction.

\paragraph{Cost of shaping counted separately} If shaping serves only the transfer, shaping $\SB$ costs $1.803\times10^{18}$ FLOPs, equal to 37.36 DiT-S epochs or 46.7\% of the 80-epoch budget of DiT-S. On $\SB$, DiT-S reaches an FID-50K of 50.35 at epoch 40 (restarted EMA), so shaping and training together take about 77.4 DiT-S epochs. Under the same protocol, DiT-S without an interface reaches 56.82 after 80 epochs. Shaping $\SBx$ costs the same. Under $x$-prediction, DiT-S on $\SBx$ is at 31.58 after the same 77.4 epochs, whereas DiT-S without an interface reaches 27.32 at the end of its budget, so this count favors transfer only under velocity prediction. %

\twocolumn[{\begin{minipage}{\textwidth}
\centering
\includegraphics{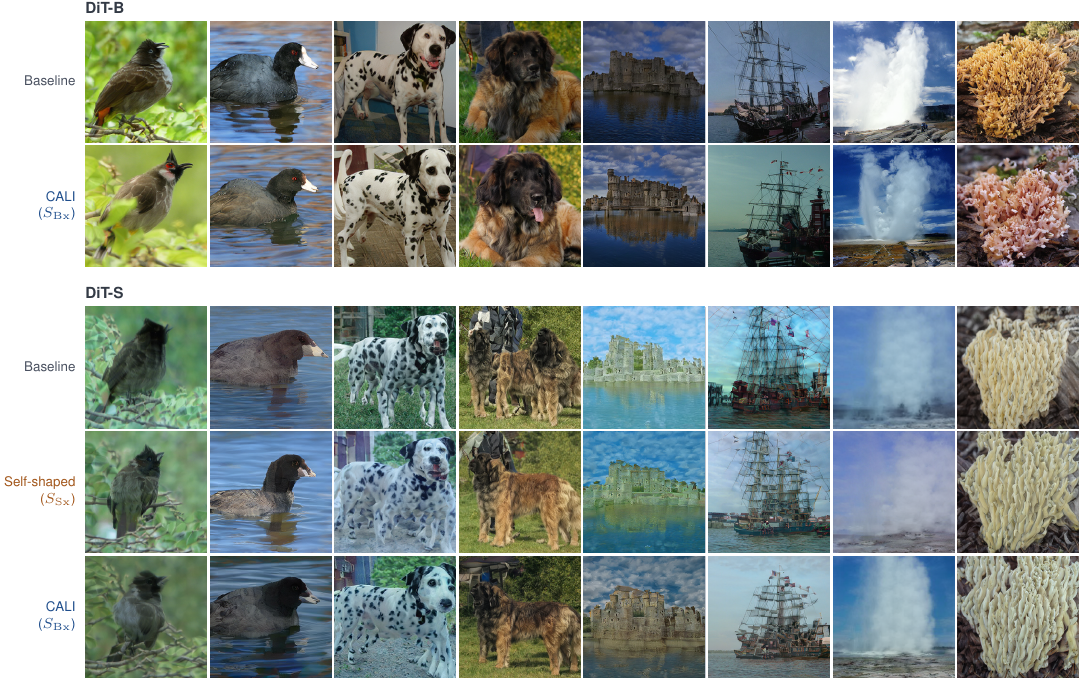}
\captionof{figure}{Samples under $x$-prediction with the same classes and initial noises as in Fig.~\ref{fig:samples}. We use the final EMA checkpoints from Table~\ref{tab:main} and classifier-free guidance at $s=4$. DiT-B continues on $\SBx$. DiT-S trains from scratch on $\Ssx$ or $\SBx$.}
\label{fig:samples-x}
\end{minipage}}]

\section{The width floor}
\label{app:floor}
\paragraph{Floor} Outside the output subspace, the velocity network predicts $b_o\Pp$. Its error is $(b_o-\epsilon+a)\Pp$, whose expected squared norm is minimized when $b_o\Pp$ equals the mean projected target. Dividing its variance by $D$ gives $F_v$ in Eq.~\eqref{eq:floor}.

Under $x$-prediction, the clean output satisfies $\hat a\Pp=b_o\Pp$. Let $c=\max(t,0.05)$. The converted velocity error outside the subspace is
\[
 e\Pp=\big[(1+(1-t)/c)a+(t/c-1)\epsilon-b_o/c\big]\Pp.
\]
Taking the variance conditional on $t$ and then averaging gives the lower bound used numerically,
\[
 \begin{gathered}
 F_x^{\mathrm{clamp}}=D^{-1}\tr\!\big[\Pp(A_x\Sigma_a+B_x I)\Pp\big],\\
 A_x=\mathbb E[(1+(1-t)/c)^2],\quad B_x=\mathbb E[(t/c-1)^2].
 \end{gathered}
\]
Without the clamp, $c=t$ gives $A_x=\bar w$ and $B_x=0$ as in Eq.~\eqref{eq:floor}. Only draws with $t<0.05$ contribute to $B_x$. %

\newpage %
\paragraph{Fill at sampling} Consider the Euler sampler from $t_0=1$ to the last time $t_N$. Under velocity prediction, the outside components end at $\epsilon\Pp-(t_0-t_N)b_o\Pp$, which is the initial noise at unit scale around a constant. Under $x$-prediction, each step multiplies $(a_t-b_o)\Pp$ by $t_{k+1}/t_k$ (all evaluation times $t_k$ with $k<N$ exceed 0.05), so the outside components end at $(b_o+t_N(\epsilon-b_o))\Pp$, with $t_N=0.0069$. The oracle decoding of \S\ref{sec:oracle} uses exactly these fills. %

\paragraph{Checks} On synthetic data, the projector is idempotent to $7.8\times10^{-16}$, the analytic expressions agree with Monte Carlo estimates to within 0.4\%, and the two fills agree with the sampler driving a network restricted to the subspace to $1.5\times10^{-7}$. On the checkpoints, $\tr\Sigma_e/D$ agrees with the training loss at the same step to within 0.4\%, and the error outside the output subspace is 0.997 of the floor for the three velocity-prediction checkpoints and 0.984 and 0.983 of it for the two $x$-prediction checkpoints. %

\clearpage
\bibliographystyle{elsarticle-num}
\bibliography{references}
\end{document}